\documentclass[conference]{IEEEtran}
\usepackage{times}

\let\labelindent\relax
\usepackage{enumitem}
\usepackage[numbers]{natbib}
\usepackage{multicol}
\usepackage[bookmarks=true]{hyperref}
\usepackage{graphicx}
\usepackage{amsmath}
\usepackage{amssymb}
\usepackage{amsthm}
\usepackage{xcolor}
\usepackage{booktabs}
\usepackage{pgfplots}
\usepackage{algorithm}
\usepackage{amsthm}
\usepackage{algpseudocode}
\usepgfplotslibrary{groupplots}
\pgfplotsset{compat=1.18}

\usepackage{xcolor} 

\newcommand{\VnineEndPreview}

\theoremstyle{definition}
\newtheorem{definition}{Definition}
\theoremstyle{theorem}
\newtheorem{theorem}{Theorem}
\theoremstyle{proposition}
\newtheorem{proposition}{Proposition}
\theoremstyle{lemma}
\newtheorem{lemma}{Lemma}

\begin{document}

\title{What Should We Collect Next? Budget-Aware \\Data Mixture Allocation for Policy Hill Climbing}

\author{
\authorblockN{Xinyuan Liu}
\authorblockA{School of Computing and Augmented Intelligence\\
Arizona State University\\
Tempe, AZ, USA\\
Email: xinyua11@asu.edu}
\and
\authorblockN{Ransalu Senanayake}
\authorblockA{School of Computing and Augmented Intelligence\\
Arizona State University\\
Tempe, AZ, USA\\
Email: ransalu@asu.edu}
}

\maketitle

\begin{abstract}
Robot policies are often improved through hill climbing, an iterative process of collecting new demonstration data, updating the policy, and evaluating it. Each hill-climbing step typically has a limited collection budget, and some demonstrations cost substantially more to obtain than others. Collecting data uniformly across available demonstration sources---which may, for instance, differ in task type, demonstrator proficiency, or collection environment (simulation vs. real world)---can be inefficient, as tasks may improve at different rates and plateau at different performance levels, while demonstration sources vary in their collection costs and learning benefits. \emph{We study how to allocate each hill-climbing step's budget to collect a mixture of demonstrations from available sources so that a single policy meets all task-specific success targets at the lowest cumulative collection cost.} We propose \textit{Budget-Aware Adaptive Data Mixture} (\textit{BudgetMix}), which uses a surrogate model to actively predict how candidate demonstration mixtures affect success rates across tasks. BudgetMix uses these predictions and source-specific collection costs to adapt the demonstration mixture over successive hill-climbing steps under a per-step budget constraint, updating the surrogate as changes in task success rates become observable. Across five simulated settings and a physical Unitree G1 humanoid, experiments with behavioral cloning policies, diffusion policies, and vision-language-action (VLA) models show that \textit{BudgetMix} reduces cumulative data collection cost by up to half while meeting all task success targets. Project website: \url{https://liuuuxy.github.io/budgetmix/}
\end{abstract}

\IEEEpeerreviewmaketitle

\section{Introduction}
\label{sec:des}

How should a robot data collector spend the next hour collecting data? Consider a single policy learning both to pick up cubes and to stack them. Early in training, missed grasps may account for most failures across both tasks, making short pickup demonstrations an efficient way to improve both skills. Later, the robot may grasp reliably yet topple the stack when releasing the top cube. At that point, a full stacking demonstration, though more expensive to collect, may be worth more than several additional pickups, because it directly targets the release behavior the robot still struggles with.

We study this problem as \emph{policy hill climbing with a fixed data collection budget per hill-climbing step}. When further training on the current dataset yields little improvement, we want a method to select a new demonstration mixture within that budget, retrains the policy, and evaluates it across all tasks. Because robot data collection is expensive, we measure each hill-climbing step budget in practical terms, such as collector time or monetary cost, which can span hours to days for small models and days to months for large ones. In addition, the downstream application typically dictates \textit{a target success rate for each task} when the policy is multi-task. In warehouse palletizing, for example, an operator might require a higher success rate for stacking than for pickup: a missed grasp can often be retried, whereas a failed placement can topple an entire stack. Our objective is therefore to minimize the total collection cost required for a single policy to meet every task's target. Under this criterion, a gain on pickup cannot compensate for a shortfall on stacking, even if they raise average success.

\begin{figure}[t]
    \centering
    \includegraphics[width=\columnwidth]{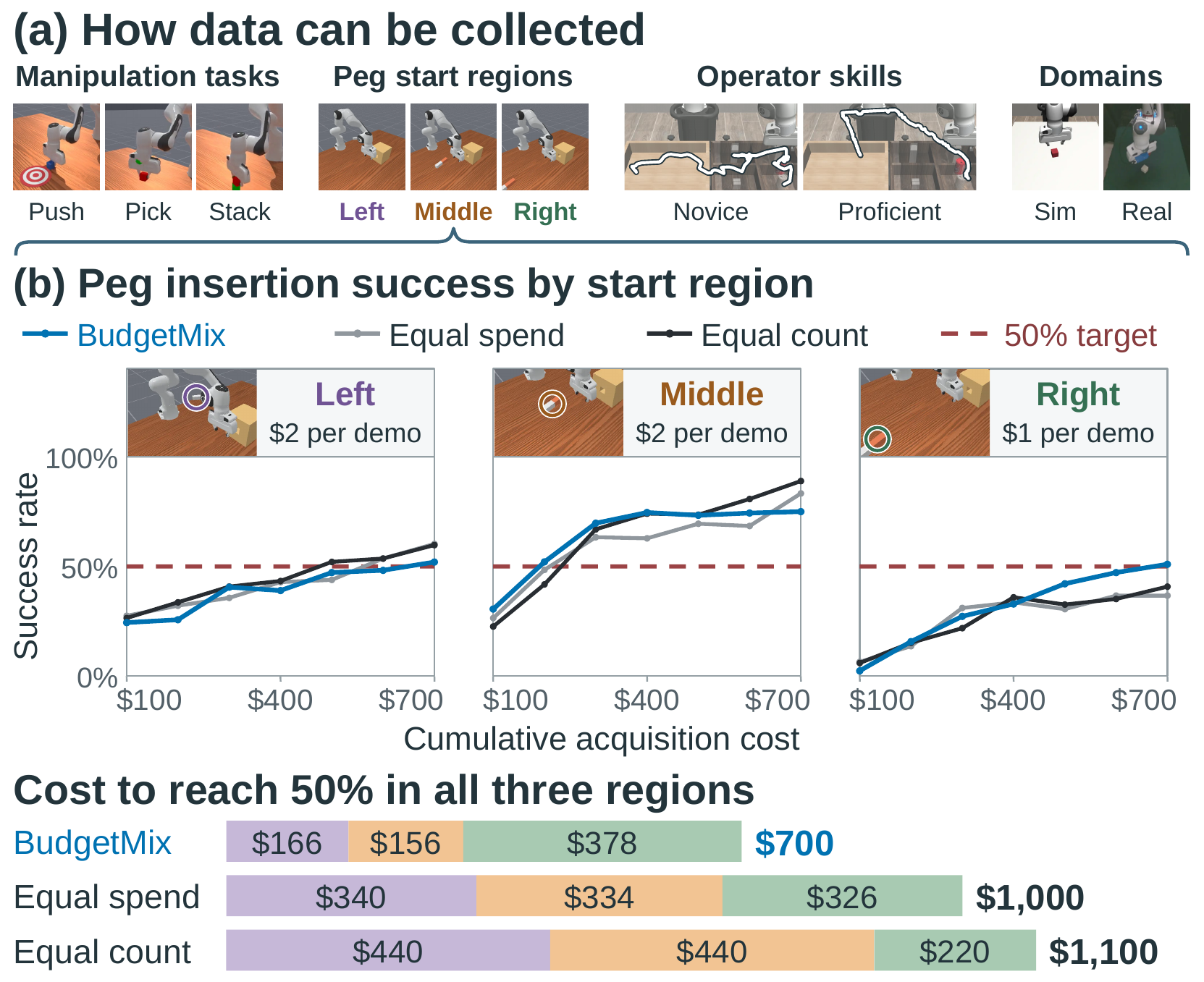}
    \vspace{-1.5em}
    \caption{Demonstration sources can differ by task, start region, operator skill, or collection domain. (b) Peg insertion demonstrations cost 2, 2, and 1 units for the left, middle, and right regions, respectively. BudgetMix first reaches 50\% success in all three regions at 700 cost units, versus 1,000 for Equal spend and 1,100 for Equal count. Curves show success on evaluation rollouts through 700 units. Bars show regional spending when all three targets are first met.}
    \label{fig:hillclimb-teaser}
    \vspace{-1em}
\end{figure}

Prior works improve robot policies by reweighting existing datasets or guiding new data collection. Some methods use additional policy training runs to estimate the value of different data sources, while others use feedback from earlier rounds. We study how to allocate a fixed budget at each hill-climbing step when sources differ in cost and their benefits change as a single shared policy improves. We use successive evaluations of that policy to guide collection, with the goal of meeting every task's success target at the lowest cumulative cost.

Two intuitive allocation strategies illustrate the difficulty. Splitting collector time equally across sources ignores differences in how quickly tasks improve, wasting budget on tasks that already yield diminishing returns. Alternatively, allocating time in proportion to each task's shortfall (i.e., the difference between the target success and current success) captures how much improvement is needed, but overlooks how cost-effectively that gap can be closed. A task's shortfall does not necessarily reflect its responsiveness to new demonstrations, and that responsiveness shifts across successive hill-climbing steps. Moreover, demonstrations collected for one task may improve or degrade performance on others. In peg insertion (Fig.~\ref{fig:hillclimb-teaser}(b)), for instance, demonstrations from the right region cost half as much as those from the left or middle, yet at a cumulative cost of 700 units, right-region success remains below 50\% under both equal demonstration counts and equal spending. Neither heuristic accounts for these heterogeneous, interdependent, and evolving learning dynamics.

\textbf{Hypotheses.} We hypothesize adaptive data mixtures to yield larger savings over uniform allocation when sources differ in cost or learning benefit, or when tasks have unequal gaps to their targets. Conversely, when these differences are small, uniform allocation may remain competitive. Because the marginal benefit of each source evolves as the policy improves, the most cost-effective mixture should also adapt over time. These hypotheses motivate three desiderata:

\begin{enumerate}[label={}, leftmargin=1em, itemindent=0pt, itemsep=0pt]
    \item \textbf{Desideratum 1: Attain all targets cost-effectively.} Make steady progress toward each task's required success rate within the per-step budget, minimizing total collection cost until the policy meets all targets.
    \item \textbf{Desideratum 2: Preserve performance across tasks.} Collecting additional data from one source should improve the intended task without degrading others. Across hill-climbing steps, the policy should reduce the total remaining shortfall while maintaining any targets it has already reached.
    \item \textbf{Desideratum 3: Adapt the mixture to changing returns.} The data mixture should reflect how much progress each source can contribute toward remaining targets per unit of collection cost. Because tasks improve at different rates and plateau at different levels, the optimal mixture changes from one hill-climbing step to the next.
\end{enumerate}

To satisfy these desiderata, we propose Budget-Aware Adaptive Data Mixture (\textbf{BudgetMix}), which uses past policy evaluations to predict how candidate demonstration mixtures will close each task's remaining gap to its success target. Combining these uncertainty-aware predictions with adaptive priors, it selects a cost-effective batch within each step's budget. Subsequent policy evaluations refine the model and guide future collection. Our contributions are threefold:
\begin{enumerate}
    \item We formulate multi-task policy hill climbing as a sequential data collection problem with source-specific costs, per-step budgets, and task-specific success targets.
    \item We introduce BudgetMix, which models how a shared policy responds to data from different data sources and adapts the demonstration mixture at each step.
    \item We empirically and theoretically investigate when adaptive mixtures reduce the cost of meeting all targets. 
\end{enumerate}

\section{Related Work}

\noindent \textbf{Data for hill climbing in established ML applications.} Iterative policy improvement, or hill climbing, proceeds in rounds of evaluating the current model, gathering targeted data to address observed weaknesses, and retraining. In autonomous driving, teams can mine existing fleet logs for scenes similar to observed failures and prioritize them for annotation~\cite{haussmann2020scalable,lu2026activead}. Similarly, language model developers adjust training mixtures over large pre-collected corpora to target specific capabilities, as in DoReMi~\cite{xie2023doremi}, RegMix~\cite{liu2025regmix}, and OLMo~2~\cite{olmo20242}. In robot manipulation, however, addressing a weakness typically requires an operator to physically reset a scene and collect new demonstrations from scratch. Large-scale datasets such as Open X-Embodiment~\cite{o2024open} and DROID~\cite{khazatsky2024droid} illustrate the scale of this bottleneck, DROID requires 50 collectors to gather 350 hours of robot interaction over a year. Unlike offline curation from existing logs, each hill-climbing step in robotics forces a commitment of limited operator time and budget \emph{before} retraining and measuring the resulting performance gain.

\noindent \textbf{Data selection vs. collection for robot learning}. Prior work on data efficiency in robot learning falls into two categories: selecting from existing datasets and guiding new collection. Offline methods such as Behavior Retrieval~\cite{du2023behavior}, ReMix~\cite{remix}, and DataMIL~\cite{dass2026datamil} filter or reweight already-collected corpora via state-action similarity, excess imitation loss, or estimated task influence. In contrast, we do not assume access to a pre-collected
data pool. Methods that guide new collection differ in how they allocate the next batch. Failure-driven approaches~\cite{sagar_failures_2024,zheng2026rewind} such as RoboMD~\cite{sagar_robomd_2026}, AdaDemo~\cite{mu2024adademo}, and Mulligan~\cite{ankile2026mulligan} direct new demonstrations or human-supervised rollouts toward initial states where the current policy fails. Value-estimation approaches instead predict the benefit of additional data: Factored Scaling Curves (FSC)~\cite{zha2025guiding} allocate demonstrations using predicted performance gains over individual or paired environmental factors, Data-Efficient Multitask DAgger~\cite{fu2025data} distributes expert queries based on task success or recent learning progress, and GUILD~\cite{dass2026guild} collects from the task whose demonstrations are estimated to most reduce imitation loss on a target dataset. However, these methods either require auxiliary training runs to fit scaling curves, rely on proxy metrics such as loss or failure frequency rather than direct task-success gains, or assume uniform per-trajectory collection costs. In contrast, BudgetMix formulates mixture allocation as a utility maximization problem, leveraging evaluations from prior hill-climbing steps to model how candidate mixtures will close remaining performance gaps across a single shared policy while accounting for cross-source transfer, diminishing returns, and source-specific collection costs, minimizing the cumulative cost required to satisfy all task-specific success targets simultaneously.

\section{Methodology}
\label{sec:bm-methodology}

\subsection{Problem setup}
\label{sec:bm-setup}
We consider a single robot policy evaluated on $K$ tasks. Let $\pi_t$ denote the policy after $t$ hill-climbing steps, with $\pi_0$ trained on the initial dataset $\mathcal D_0$. For each task $k$, let $p_k(\pi_t)$ be its success probability and $\tau_k\in[0,1]$ its target success rate. The remaining gap is $g_{t,k}=[\tau_k-p_k(\pi_t)]_+$, where $[z]_+=\max\{z,0\}$. A policy meets all requirements once every gap reaches zero at the same checkpoint.

\par\smallskip\noindent\textbf{Demonstration mixtures.}
The collector can obtain demonstrations from $S$ sources at per-demonstration costs $c_s>0$. A candidate mixture $\mathbf m=(m_1,\ldots,m_S)^\top\in\mathbb Z_{\geq 0}^S$ specifies how many new demonstrations to collect from each source, yielding the dataset and cost
\begin{equation}
 \mathcal D(\mathbf m)=\biguplus_{s=1}^S\mathcal D_s(m_s),
 \qquad c(\mathbf m)=\sum_{s=1}^S c_s m_s ,
 \label{eq:bm-cost}
\end{equation}
where $\mathcal D_s(m_s)$ contains the $m_s$ newly collected demonstrations from source $s$. A source may correspond to a task, a start region, an operator's proficiency, or a collection environment. For example, two groups of operators can supply demonstrations for one task, so $S$ and $K$ need not coincide.

\begin{definition}[Policy hill climbing]
When further training on $\mathcal D_t$ yields negligible
improvement and $\exists k:g_{t,k}>0$, a hill-climbing step
collects a mixture $\mathbf m_t$ within budget $B_t$, augments
the dataset, and updates the policy:
\begin{align}
    \mathcal D_{t+1}
    &=\mathcal D_t\biguplus\mathcal D(\mathbf m_t),\label{eq:bm-data}\\
    \pi_{t+1}
    &=\operatorname{Train}(\pi_t,\mathcal D_{t+1}).\label{eq:bm-policy}
\end{align}
The updated policy $\pi_{t+1}$ is evaluated across all $K$ tasks.
\end{definition}

Let $C_0$ be the collection cost of the initial dataset $D_0$, and let $C_{t+1}=C_t+c(\mathbf m_t)$. Our objective is to select successive mixtures that minimize
the cumulative collection cost
$C_T$, subject to
$c(\mathbf m_t)\leq B_t$ and $g_{T,k}=0$ for every task $k$,
where $T$ is the first step at which all targets are attained.
Let $\mathbf n_t$ denote cumulative demonstration counts
collected since initialization, with $\mathbf n_0=\mathbf 0$
and $\mathbf n_{t+1}=\mathbf n_t+\mathbf m_t$.

\subsection{Determinants of Mixture Composition}
\label{sec:detMix}

Uniform mixtures may suffice during early training, whereas
higher performance may require carefully selected
mixtures~\cite{ouyang2022training,tu2025survey,rssroboeval_2026_howtoevaluate}.
Based on our pilot experiments, we postulate three characteristics
that govern this mixture composition.

\noindent\textbf{Postulate 1 (Mixture Dynamics).}
The nonuniformity and temporal variation of cost-effective mixtures depend on:

\begin{enumerate}[leftmargin=*,itemsep=0pt,topsep=2pt]
    \item \textbf{Response heterogeneity:}
    differences in how sources affect task performance (i.e., the shape of the success vs. mixture curve),
    including learning gradient, diminishing returns and gain from other tasks.

    \item \textbf{Collection-cost heterogeneity:}
    differences in per-demonstration costs, inducing unequal
    learning benefits per unit of collection cost.

    \item \textbf{Distance-to-target heterogeneity:}
    differences in remaining task gaps, inducing asymmetric
    allocation priorities.
\end{enumerate}

We hypothesize that low heterogeneity favors near-uniform
mixtures, whereas high heterogeneity increases the benefit
of nonuniform allocation. Mixtures should evolve as marginal
learning returns and remaining target gaps change.

\subsection{BudgetMix}
\label{sec:badmix}

\begin{figure*}[t]
    \centering
    \includegraphics[width=0.9\textwidth]
    {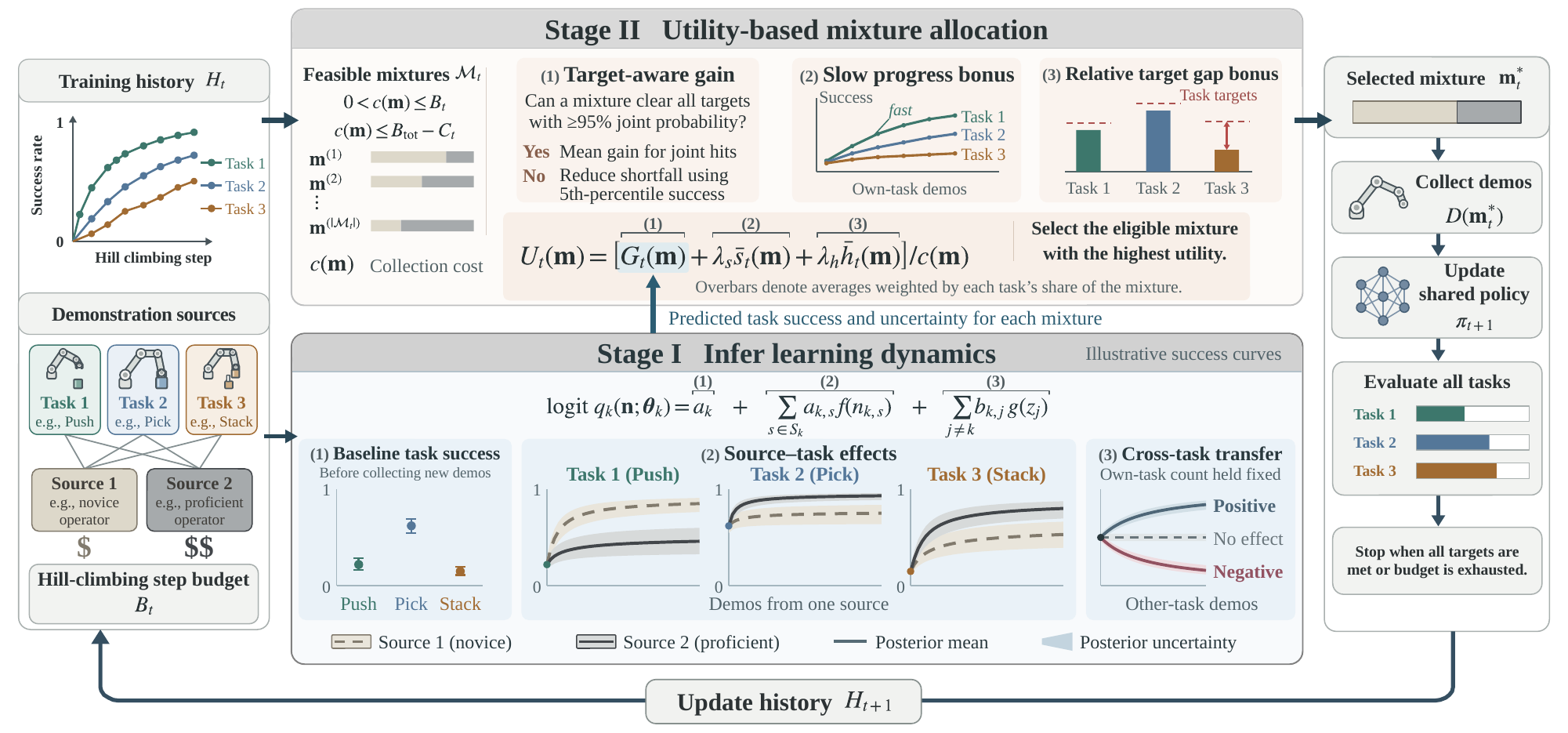}
    \vspace{-1em}
    \caption{{Overview of BudgetMix.}
    Stage I infers source--task learning effects from
    policy evaluations completed so far and predicts task-specific success rates
    and uncertainty for candidate demonstration mixtures.
    Stage II combines target-aware predicted gains with adaptive
    priors, reflecting slow learning progress and relative target
    gaps. The cost-normalized utility function selects a
    feasible mixture for collection. Subsequent evaluations of
    the updated policy inform the next hill-climbing step.}
    \label{fig:badmix-overview}
    \vspace{-1em}
\end{figure*}

We develop BudgetMix, an adaptive demonstration mixture
selection method involving two coupled Bayesian stages (Fig.~\ref{fig:badmix-overview}). Let
$\mathcal H_t$ denote the history of collected demonstration mixtures
and policy evaluations through rollouts. We formulate mixture selection as a
\emph{Bayesian decision problem}:
\begin{equation}
    \underbrace{p_t(\mathbf m\mid\mathcal O_t,\mathcal H_t)}_{\text{mixture posterior}}
    \propto
    \underbrace{
        p_t(\mathcal O_t\mid\mathbf m,\mathcal H_t)
    }_{\text{predicted improvement}}
    \underbrace{
        p_t(\mathbf m\mid\mathcal H_t)
    }_{\text{mixture prior}},
    \label{eq:outer-bayes}
\end{equation}
where $\mathcal O_t$ denotes desirable policy improvement.
Stage I infers the policy's learning response from historical
evaluations, while Stage II uses these predictions and
adaptive mixture priors to select the next mixture.

\newcounter{bmstage}
\renewcommand{\thebmstage}{Stage~\Roman{bmstage}}

\newcommand{\bmstageheading}[1]{%
  \refstepcounter{bmstage}%
  \subsubsection*{\underline{\thebmstage: #1}}%
}

\bmstageheading{Bayesian Response Modeling}
\label{sec:badmix-inner}

\paragraph{Learning response function}
We adopt a saturating power law~\cite{kaplan2020scaling,lin2025data,zha2025guiding} (term (2) in Stage I box in Fig~\ref{fig:badmix-overview}) for source-specific learning to capture finite learning benefits, while using a logarithmic function (term (3) in Stage I box in Fig~\ref{fig:badmix-overview}) for cross-task effects to allow knowledge transfer or interference to alter the effective performance ceiling, with diminishing marginal influence. For example, even when stacking performance plateaus with additional stacking demonstrations, collecting pickup demonstrations may further improve stacking success by improving shared grasping skills. We model task $k$'s success probability,
\begin{equation}
\begin{aligned}
    \operatorname{logit} q_k(\mathbf{n}; \boldsymbol{\theta}_k)
    &= \underbrace{a_k}_{\text{(1) baseline}}
    + \underbrace{\sum_{s \in \mathcal{S}_k}
    a_{k,s}
        \left[1-\left(1+\frac{n_{k,s}}{\alpha}\right)^{-1/2}\right]
    }_{\text{(2) source-specific learning for task } k} \\
    &\quad + \underbrace{
        \sum_{k' \ne k} b_{k,k'}
        \log\!\left(
            1 + \frac{\sum_{s \in \mathcal{S}_{k'}} n_{k',s}}{\beta}
        \right)
    }_{\text{(3) gain or interference from other tasks to task } k}.
\end{aligned}
\label{eq:response-model}
\end{equation}
where $n$ is the number of demos, $\boldsymbol{\theta}_k =
(a_k,\{a_{k,s}\}_{s=1}^{S},
\{b_{k,k'}\}_{k'\neq k})^\top
\in\mathbb{R}^{S+K}$,
and $\alpha$ and $\beta$ control the scaling of
source-specific and cross-task learning effects,
respectively. The intercept $a_k$ represents
the baseline log-odds of success on task $k$, while
$a_{k,s}$ captures the learning effect of demonstrations
from source $s$ on task $k$, and $b_{k,k'}$ captures
the cross-task effect of demonstrations associated with
task $k'$ on task $k$. Positive and negative coefficients
model beneficial transfer and detrimental interference,
respectively. We fit the response model using existing hill-climbing evaluations rather than auxiliary policy-training runs~\cite{zha2025guiding}.

\paragraph{Parameter inference}
To estimate the parameters $\boldsymbol{\theta}$, we adopt Bayesian inference because learning responses must be estimated from a limited number of noisy policy evaluations~\cite{Senanayake_2025}. Beyond regularizing parameter estimates in the low-data regime, Bayesian inference quantifies uncertainty in the learning benefits of candidate mixtures, enabling risk-aware allocation and joint target-attainment predictions. As additional hill-climbing evaluations become available, the posterior is refined to inform subsequent collection decisions.

We assume independent Gaussian priors
$a_k\sim\mathcal N(\operatorname{logit}\hat p_{0,k},\sigma_a^2)$, $a_{k,s}\sim\mathcal N(\mu_{k,s},\sigma_{k,s}^2)$, and $b_{k,k^\prime}\sim\mathcal N(\mu_{k,k^\prime},\sigma_{k,k^\prime}^2)$
with $\mu_{k,s}=0$ absent prior knowledge.
For each hill-climbing step $t'=0,\ldots,t$, let
$y_{t',k}$ so far denote the number of successful evaluations
out of $M$ policy evaluation rollouts, yielding the observed success rate
$\hat p_{t',k}=y_{t',k}/M$.
Let $q_{t',k}=q_k(\mathbf n_{t'};\boldsymbol\theta_k)$
denote \emph{the success probability predicted} by the learning
response model in~\eqref{eq:response-model}.
To account for extra-binomial evaluation variability (see Appendix~\ref{app:bm-dispersion}),
we use the scaled binomial log-likelihood
$
    \ell_{t',k}(\boldsymbol\theta_k)
    = \frac{1}{\phi_k}
    \Big[
        y_{t',k}\log q_{t',k}
        +(M-y_{t',k})\log(1-q_{t',k})
    \Big],
    \label{eq:response-likelihood}
$
where $\phi_k$ is a task-specific dispersion factor. The resulting posterior is
\begin{equation}
    p(\boldsymbol\theta_k\mid\mathcal H_t)
    \propto
    \underbrace{p(a_k)\prod_{s=1}^{S}p(a_{k,s}) \prod_{k \neq k^\prime}^{K}p(b_{k,k^\prime})}
    _{\text{parameter priors}}
    \underbrace{
        \prod_{t'=0}^{t}e^{\ell_{t',k}(\boldsymbol\theta_k)}
    }_{\text{evaluations so far}}.
    \label{eq:inner-bayes}
\end{equation}
We obtain a MAP estimate $\hat{\boldsymbol\theta}_{t,k}$
subject to $a_k\geq0$ and approximate the posterior via
Laplace approximation~\cite{kasprzak2025good,Senanayake_2025},
$
    p(\boldsymbol\theta_k\mid\mathcal H_t)
    \approx
    \mathcal N(\hat{\boldsymbol\theta}_{t,k},
    \boldsymbol\Sigma_{t,k}),
$
where
$
    \boldsymbol\Sigma_{t,k}^{-1}=
    -\left.
    \nabla_{\boldsymbol\theta_k}^{2}
    \log p(\boldsymbol\theta_k\mid\mathcal H_t)
    \right|_{\hat{\boldsymbol\theta}_{t,k}}
    \label{eq:innerpost}
$ (see Appendix~\ref{app:bm-laplace}).

\paragraph{Posterior predictive success}
For a candidate mixture $\mathbf m$, we draw $R$
posterior parameter samples ($R=400$) and predict
$q_{t,k}^{(r)}(\mathbf m) =
q_k(\mathbf n_t+\mathbf m;\boldsymbol\theta_k^{(r)})$.
Across samples $r=1,\ldots,R$, we compute the predictive
mean, marginal lower quantile, and joint target-attainment
probability as
\begin{equation}
\label{eq:predictive-statistics}
\begin{aligned}
\mu_{t,k}(\mathbf m)
&=\operatorname{Mean}_{r}\,q_{t,k}^{(r)}(\mathbf m),\\
L_{t,k}(\mathbf m)
&=\operatorname{Quantile}_{0.05,r}\,q_{t,k}^{(r)}(\mathbf m), \text{and}\\
\widehat P_t^{\mathrm{joint}}(\mathbf m)
&=\operatorname{Mean}_{r}\,
\mathbf{1}_{\{\forall k:\,
q_{t,k}^{(r)}(\mathbf m)\geq\tau_k\}},
\end{aligned}
\end{equation}
to characterize expected task performance, conservative task performance under uncertainty, and the likelihood of simultaneously satisfying all task-specific targets, respectively (see Appendix~\ref{app:bm-anchoring}). These predictions are used in the next stage to guide mixture allocation.

\bmstageheading{Prior-Guided Mixture Allocation}
\label{sec:badmix-outer}

\paragraph{Target-aware gain}
\label{sec:target_gain}

To address the three desiderata introduced in \S~\ref{sec:des}, this stage leverages the posterior predictive statistics from Stage I to select cost-effective mixtures that reduce target shortfalls, preserve attained performance, and adapt to evolving learning responses. For a vector of empirical task success probabilities 
$\hat{\mathbf{p}}_t =
(\hat{p}_{t,1}, \ldots, \hat{p}_{t,K})^\top$ estimated from policy evaluation rollouts at hill-climbing step $t$, we define the weighted target shortfall as
$D(\hat{\mathbf p}_t)=\sum_k w_{t,k}[\tau_{t,k}-\hat{p}_{t,k}]_+$,
where $w_{t,k}\geq0$ and $\sum_k w_{t,k}=1$. Users can specify $w_{t,k}$ to prioritize reducing shortfalls 
in more critical tasks (e.g., stacking over pickup, where 
failures may have greater operational consequences). For simplicity, we assume uniform task weights $w=1/K$ and keep both task weights and success targets fixed across hill-climbing steps. The positive-part operator ensures that improvements beyond a task's target cannot compensate for another task's shortfall.

Using marginal lower quantiles $\mathbf{L}_t(\mathbf{m}) =
(L_{t,1}(\mathbf{m}), \ldots, L_{t,K}(\mathbf{m}))^\top$,
we conservatively estimate the reduction in target 
shortfall as
\begin{equation}
    \Delta_t(\mathbf m)=
    \underbrace{D(\hat{\mathbf p}_t)}
    _{\text{current shortfall}}
    -
    \underbrace{D(\mathbf L_t(\mathbf m))}
    _{\text{predicted shortfall}}.
    \label{eq:shortfall-gain}
\end{equation}
The first term measures the current target shortfall, while the second estimates the remaining shortfall after collecting mixture $\mathbf{m}$ using the 5th percentiles of the posterior predictive distributions. Since 95\% of the predicted outcomes for each task lie at or above its 5th percentile (for continuous distributions), this formulation favors mixtures whose learning benefits remain substantial even under unfavorable predicted outcomes, rather than mixtures with high expected gains but large predictive uncertainty. 

Let $\mathcal E_t$ denote the eligible budget-feasible
mixtures (see Appendix~\ref{app:bm-protocol}) and
$\mathcal F_t=\{\mathbf m\in\mathcal E_t:
\widehat P_t^{\mathrm{joint}}(\mathbf m)\geq0.95\}$ the subset of mixtures predicted to satisfy all task targets with at least 95\% posterior probability.
We restrict the candidate search space $\mathcal{E}'_t$
to $\mathcal{F}_t$ if nonempty and to $\mathcal{E}_t$
otherwise, and adapt the gain function according to
two optimization regimes:
\begin{equation}
G_t(\mathbf{m}) =
\underbrace{
\mathbf{1}_{\mathcal{F}_t\neq\varnothing}
\bar{G}_t(\mathbf{m})
}_{\text{target attainment}}
+
\underbrace{
\mathbf{1}_{\mathcal{F}_t=\varnothing}
\Delta_t(\mathbf{m})
}_{\text{shortfall reduction}}.
\label{eq:gain_m}
\end{equation}
where the \emph{target-attainment regime} maximizes
predicted mean success gain
$\bar{G}_t(\mathbf{m}) =
\sum_k w_k[\mu_{t,k}(\mathbf{m})-\hat{p}_{t,k}]$,
while the \emph{shortfall-reduction regime} maximizes
conservative progress toward unmet targets. The improvement likelihood (refer (\ref{eq:outer-bayes}))
\begin{equation}
    p_t(\mathcal O_t\mid\mathbf m,\mathcal H_t)
    \propto
    \exp\left(\eta G_t(\mathbf m)/{c(\mathbf m)}\right),
    \label{eq:improvement-likelihood}
\end{equation}
favors mixtures with greater
predicted gain per unit collection cost, where $\eta>0$. 

\paragraph{Adaptive mixture priors}
\label{sec:ada_mix_prior}
Predicted gains alone may neglect slowly improving tasks
or tasks with large remaining gaps. Since demonstration sources and evaluation tasks need not
have a one-to-one correspondence, we introduce a task--source
association matrix $\mathbf A \in [0,1]^{K\times S}$,
where $A_{k,s}$ denotes the degree to which source $s$
is associated with task $k$, with $\sum_k A_{k,s}=1$.
We map task-specific priorities to source-specific
collection preferences as
$\tilde{s}_{t,s}=\sum_k A_{k,s}s_{t,k}$, where
$s_{t,k}$ is the slow-progress score computed from success-rate gradients so far, and
$\tilde{h}_{t,s}=\sum_k A_{k,s}
[\tau_k-\hat{p}_{t,k}]_+/\tau_k$.
We define the adaptive mixture prior as
\begin{equation}
    p_t(\mathbf m\mid\mathcal H_t)
    \propto
    \exp\left(
        \frac{\eta}{c(\mathbf m)}
        \frac{\sum_s m_s(\lambda_s \tilde{s}_{t,s}+\lambda_h \tilde{h}_{t,s})}
        {\sum_s m_s}
    \right),
    \label{eq:mixture-prior}
\end{equation}
where $\lambda_s,\lambda_h\geq0$ control the adaptation strengths.

\paragraph{Mixture selection}
Plugging the improvement likelihood in~\eqref{eq:improvement-likelihood} and mixture prior in~\eqref{eq:mixture-prior}
into~\eqref{eq:outer-bayes}, a \emph{maximum a posteriori} (MAP) estimation yields (Appendix~\ref{app:bm-selection}) the utility function $U_t(\mathbf m)=$
\begin{equation}
\label{eq:utility}
\boxed{
\frac{1}{c(\mathbf m)} \Big[
  \underbrace{G_t(\mathbf m)}_{\text{predicted gain}}
  + \underbrace{
      \lambda_s \frac{\sum_s m_s \tilde{s}_{t,s}}{\sum_s m_s}
    }_{\text{slow-progress bonus}}
  + \underbrace{
      \lambda_h \frac{\sum_s m_s \tilde{h}_{t,s}}{\sum_s m_s}
    }_{\text{target-gap bonus}}\Big]
}
\end{equation}

Given total budget $B_{\mathrm{tot}}$ and cumulative
cost $C_t$, the budget-feasible mixture space is
$
    \mathcal M_t=
    \left\{\mathbf m\in\mathbb Z_{\geq0}^{S}:
    0<c(\mathbf m)\leq\min(B_t,B_{\mathrm{tot}}-C_t)\right\}.
$
Additional eligibility constraints (Appendix~\ref{app:bm-protocol}) restrict the search to
$\mathcal E_t\subseteq\mathcal M_t$.
BudgetMix selects the mixture allocation
\begin{equation}
        \mathbf m_t^*=
    \arg\max_{\mathbf m\in\mathcal E_t'}U_t(\mathbf m).
    \label{eq:batch-selection}
\end{equation}
The selected demonstrations are collected, the
policy is updated, and task evaluations
inform the next allocation.

Algorithm~1 summarizes the complete loop, requiring $R \times K \times \lvert\mathcal E_t\rvert$ task predictions and a single policy update per hill-climbing step.

\par\smallskip\noindent\begin{minipage}{\linewidth}
\small
\hrule\smallskip
\noindent\textbf{Algorithm 1}\quad BudgetMix\par\smallskip\hrule\smallskip
\noindent\textbf{Inputs}\quad Initial data $\mathcal D_0$ and policy $\pi_0$, costs $c_s$, targets $\tau_k$, budgets $B_t$ and $B_{\mathrm{tot}}$, source associations $A$, task weights, priority coefficients and collection constraints.
\begin{enumerate}[leftmargin=1.8em,label=\arabic*.,itemsep=2.5pt]
\item Set $t=0$, $\mathbf n_0=\mathbf 0$ and $C_0=\operatorname{cost}(\mathcal D_0)$. Evaluate $\pi_0$ on every task to initialize $\mathcal H_0$.
\item \textbf{Repeat} while some $\hat p_{t,k}<\tau_k$ and $C_t<B_{\mathrm{tot}}$.
\begin{enumerate}[label=(\alph*),leftmargin=1.5em,itemsep=2.0pt]
\item Form $\mathcal E_t\subseteq\mathcal M_t$ using Appendix~\ref{app:bm-protocol}. Stop if $\mathcal E_t$ is empty.
\item Fit the response model in Eq.~\eqref{eq:response-model}
to $\mathcal H_t$ using the posterior in Eq.~\eqref{eq:inner-bayes}.
Compute the statistics in Eq.~\eqref{eq:predictive-statistics}
for each candidate.

\item Set $\mathcal E'_t=\mathcal F_t$ if
$\mathcal F_t\neq\varnothing$ and $\mathcal E'_t=\mathcal E_t$
otherwise. Compute $\Delta_t$ and $G_t$ using
Eqs.~\eqref{eq:shortfall-gain} and~\eqref{eq:gain_m}, respectively.

\item Map both task priorities to sources via $\mathbf A$
to form the prior in Eq.~\eqref{eq:mixture-prior}.

\item Choose $\mathbf m_t^\star$ maximizing the utility $U_t$
in Eq.~\eqref{eq:utility} over $\mathcal E'_t$,
resolving ties as in Appendix~\ref{app:bm-protocol}.

\item Collect $\mathcal D(\mathbf m_t^\star)$.
Update the data and policy using
Eqs.~\eqref{eq:bm-data} and~\eqref{eq:bm-policy}.
Set $\mathbf n_{t+1}=\mathbf n_t+\mathbf m_t^\star$
and $C_{t+1}=C_t+c(\mathbf m_t^\star)$.

\item Evaluate $\pi_{t+1}$ on every task.
Append $\mathbf m_t^\star$ and the rollout results
to $\mathcal H_t$ to form $\mathcal H_{t+1}$,
then increment $t$.
\end{enumerate}
\item \textbf{Return} $\pi_t$, $C_t$, the observed task success rates and whether every target was met.
\end{enumerate}
\smallskip\hrule
\end{minipage}\par\smallskip

\begin{figure*}[!t]
  \centering
  \includegraphics[width=\textwidth]{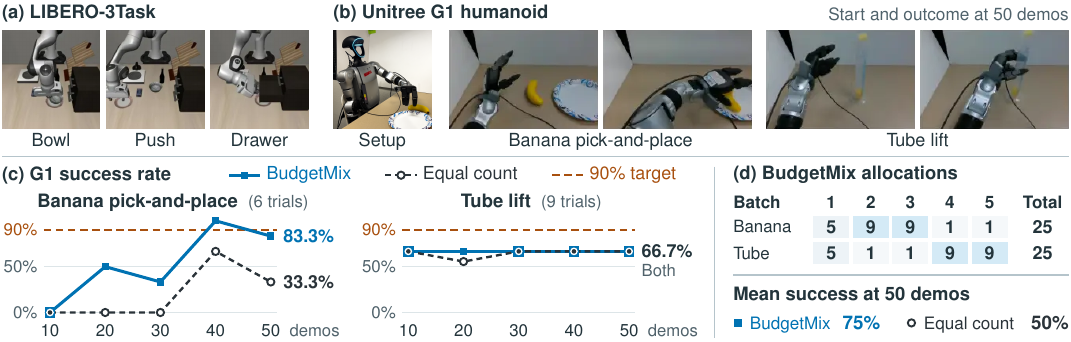}
  \vspace{-1em}
  \caption{(a) LIBERO-3Task and (b) Unitree G1 manipulation tasks.
  The LIBERO scenes and the external G1 view are illustrations. The start
  and outcome frames come from G1 rollouts after 50 demonstrations.
  (c) Both schedules collected 25 demonstrations per task. BudgetMix
  achieved 5/6 banana successes versus 2/6 for Equal count. Both achieved
  6/9 tube lifts. Mean success weights the two tasks equally.}
  \label{fig:g1}
\end{figure*}

\subsection{Submodular Structure and Collection Efficiency}

Given the cost of data collection and policy retraining, we exploit the submodular structure of diminishing learning returns to establish guarantees on per-step allocation quality and cumulative collection efficiency. Fix the initial policy and dataset, and assume that the
true task success probabilities $\mathbf p(\mathbf n)$
depend only on cumulative demonstration counts.
If each $p_k(\mathbf n)$ is monotone DR-submodular,
then the accumulated progress
$F(\mathbf n)=D_0-D(\mathbf p(\mathbf n))$ is also
monotone DR-submodular~\cite{soma2018maximizing}, where
$D_t=D(\mathbf p(\mathbf n_t))$ is the true weighted
target shortfall associated with~\eqref{eq:shortfall-gain}.
Define the marginal improvement of a candidate mixture as
$g_t(\mathbf m)=F(\mathbf n_t+\mathbf m)-F(\mathbf n_t)$.

\begin{theorem}[Per-step collection efficiency]
\label{thm:local-efficiency}
Under monotone DR-submodular learning responses,
maximizing $g_t(\mathbf m)$ over the budget-feasible
mixture space $\mathcal M_t$ is a submodular maximization
problem on the integer lattice. For heterogeneous
collection costs, with $\varepsilon$ tolerance, there exists an approximation algorithm
that returns a feasible mixture $\tilde{\mathbf m}_t$
satisfying
\begin{equation}
    g_t(\tilde{\mathbf m}_t)
    \geq (1-1/e-\varepsilon)
    \max_{\mathbf m\in\mathcal M_t} g_t(\mathbf m),
\end{equation}
without exhaustive mixture enumeration
\cite{soma2018maximizing}.
\end{theorem}

\begin{theorem}[Cumulative collection efficiency]
\label{thm:global-efficiency}
Under monotone learning responses with approximate
diminishing-returns parameter $\gamma\in(0,1]$,
suppose the eligible mixtures have a bounded residual
fractional-cover cost $\Phi_t\leq\Phi$ relative to a
target-reaching plan, and the selected mixture achieves
a $\chi$-approximation to the maximum marginal
improvement per unit cost, up to additive error
$\epsilon$. Then the remaining shortfall
\begin{equation}
    D_T \leq H + e^{-\chi\gamma(C_T-C_0)/\Phi}[D_0-H]_+,
    \label{eq:global-collection-efficiency}
\end{equation}
where $H=\Phi\epsilon/(\chi\gamma)$ and $C_t$ is the cumulative cost at step $t$.
\end{theorem}

Theorem~\ref{thm:local-efficiency} establishes the
computational tractability of approximately optimal
per-step mixture allocation, whereas
Theorem~\ref{thm:global-efficiency} characterizes the
decay of the remaining target shortfall as a function
of cumulative physical collection cost.
The proofs, assumptions, and applicability to
BudgetMix's utility in~\eqref{eq:utility} are detailed in
Appendix~\ref{app:submodular}.

\section{Experiments} 
\label{sec:experiments}

Our experiments test four facets of the research hypothesis:
(\textbf{RQ1})~Does BudgetMix lower collection cost when all tasks share a fixed success target?
(\textbf{RQ2})~Does it adapt when tasks have unequal targets?
(\textbf{RQ3})~Does it take into account the cost differences in demonstration sources?
(\textbf{RQ4})~When is an adaptive mixture beneficial?

\subsection{Experimental Setups}
\label{sec:experimental-setup}

\begin{table}[!t]
\centering
\caption{Evaluation domains, demonstration sources with source/task counts $(S, K)$, policy classes, step/total budgets $(B_t / B_{\text{tot}})$, and evaluation rollouts per checkpoint.}
\vspace{-1em}
\label{tab:domains}
\footnotesize
\setlength{\tabcolsep}{3.5pt}
\begin{tabular}{@{}llll@{}}
\toprule
Domain & Sources $(S, K)$ & Policy & $B_t / B_{\text{tot}}$ (Eval) \\
\midrule
Peg-Regions    & Left/Middle/Right (3,3)             & Diffusion & 100/1500 (100) \\
Cube-3Task     & Push/Pick/Stack (3,3)   & Diffusion & 50/1500 (1000) \\
Can-Skill & Novice/Prof. (2,1)      & Diffusion & 8/72 (100)     \\
Lift-Sim2Real  & Sim/Real (2,1)          & BC-RNN    & 90/540 (100)   \\
LIBERO-3Task   & Bowl/Push/Drawer (3,3)  & SmolVLA   & 15/75 (20)     \\
G1-Real        & Tube/Banana (2,2)       & SmolVLA   & 10/50 (9/6)    \\
\bottomrule
\end{tabular}
\end{table}

\begin{table*}[t]
\centering
\scriptsize
\setlength{\tabcolsep}{2.4pt}
\renewcommand{\arraystretch}{1.15}
\caption{Cost at unit prices (mean $\pm$ sample SD across
seeds 31--33). Costs count demonstrations through the first
joint target hit, assigning 1,500 to each miss. If all three
seeds miss, $M(\cdot)$ reports the final worst-task gap in
percentage points. Bold marks the lowest mean cost or,
if all methods miss, the smallest mean gap.}
\label{tab:bx-main}
\resizebox{\textwidth}{!}{%
\begin{tabular}{@{}l*{6}{c}@{\hspace{9pt}}*{6}{c}@{}}
\toprule
& \multicolumn{6}{c}{\textbf{Peg-Regions (Left/Middle/Right)}}
& \multicolumn{6}{c}{\textbf{Cube-3Task (Push/Pick/Stack)}} \\
\cmidrule(lr){2-7}\cmidrule(lr){8-13}
& \multicolumn{3}{c}{Uniform targets (\%, RQ1)}
& \multicolumn{3}{c}{Asymmetric targets (\%, RQ2)}
& \multicolumn{3}{c}{Uniform targets (\%, RQ1)}
& \multicolumn{3}{c}{Asymmetric targets (\%, RQ2)} \\
\cmidrule(lr){2-4}\cmidrule(lr){5-7}
\cmidrule(lr){8-10}\cmidrule(lr){11-13}
Method
& 25 & 50 & 75 & 60/50/40 & 40/60/50 & 50/40/60
& 25 & 50 & 75 & 60/50/40 & 40/60/50 & 50/40/60 \\
\midrule
Equal count
& $\mathbf{327}{\pm}60$
& $957{\pm}151$
& $M(18.3{\pm}2.5)$
& $768{\pm}202$
& $996{\pm}198$
& $1345{\pm}136^{\dagger}$
& $144{\pm}0$
& $320{\pm}55$
& $M(13.3{\pm}2.3)$
& $832{\pm}147$
& $320{\pm}55$
& $400{\pm}28$ \\

Failure-targeted
& $399{\pm}100$
& $766{\pm}58$
& $M(11.0{\pm}4.4)$
& $\mathbf{666}{\pm}58$
& $766{\pm}115$
& $1099{\pm}100$
& $131{\pm}29$
& $281{\pm}58$
& $M(11.3{\pm}2.3)$
& $781{\pm}189$
& $315{\pm}29$
& $365{\pm}58$ \\

Target-proportional
& $\mathbf{327}{\pm}60$
& $957{\pm}151$
& $M(18.3{\pm}2.5)$
& $799{\pm}100$
& $899{\pm}173$
& $1132{\pm}153$
& $144{\pm}0$
& $320{\pm}55$
& $M(13.3{\pm}2.3)$
& $781{\pm}225$
& $281{\pm}29$
& $315{\pm}29$ \\

FSC
& $449{\pm}180$
& $M(16.0{\pm}5.0)$
& $M(41.0{\pm}5.0)$
& $1466{\pm}58^{\ddagger}$
& $M(16.0{\pm}5.0)$
& $M(26.0{\pm}5.0)$
& $M(22.8{\pm}0.3)$
& $M(47.8{\pm}0.3)$
& $M(72.8{\pm}0.3)$
& $M(37.8{\pm}0.3)$
& $M(47.8{\pm}0.3)$
& $M(57.8{\pm}0.3)$ \\

\midrule
BudgetMix
& $399{\pm}0$
& $\mathbf{699}{\pm}100$
& $M(\mathbf{9.7}{\pm}6.7)$
& $699{\pm}100$
& $\mathbf{632}{\pm}58$
& $\mathbf{899}{\pm}100$
& $\mathbf{130}{\pm}28$
& $\mathbf{279}{\pm}29$
& $M(\mathbf{8.4}{\pm}3.2)$
& $\mathbf{442}{\pm}1$
& $\mathbf{279}{\pm}28$
& $\mathbf{263}{\pm}29$ \\
\bottomrule
\end{tabular}%
}
\par\smallskip
{\raggedright
$^{\dagger}$ 2/3 seeds hit.
\quad $^{\ddagger}$ 1/3 seeds hit.
\quad Unmarked costs indicate 3/3 hits.\par}
\end{table*}

\paragraph{Domains and sources}
We evaluate six manipulation domains spanning distinct notions of a demonstration source (Table~\ref{tab:domains}), using state-based Diffusion
Policies~\cite{chi_diffusion_2023} and BC-RNN~\cite{mandlekar_what_2021} in simulation (ManiSkill3~\cite{taomaniskill3}, robosuite~\cite{zhu_robosuite_2025}, RoboMimic~\cite{mandlekar_what_2021}) and head-camera RGB with joint states for SmolVLA~\cite{shukor2025smolvla} (LIBERO-Goal~\cite{liu_libero_2023}, Unitree~G1). Within each comparison, all methods start from the same balanced initial dataset $\mathcal{D}_0$ (counted toward $B_{\mathrm{tot}}$) and fine-tune their previous checkpoint on $\mathcal{D}_{t+1}$ at each step.

\paragraph{Targets, metric, and baselines}
On Peg-Regions and Cube-3Task, we test uniform targets (25\%, 50\%, 75\%)
and three permutations of $(60,50,40)\%$. Cost sweeps fix targets at 50\% (Peg-Regions, Can-Skill), 75\% (LIBERO-3Task), and 90\% (Lift-Sim2Real). Can-Skill uses novice-to-proficient cost ratios of $587{:}350$ (mean demo lengths in frames) and $1{:}2$ (double the price per proficient demo).

We measure the cumulative cost $C_T$ at the first step where every task meets its target ($\hat p_{t,k}\geq\tau_k$). If a run hits $B_{\mathrm{tot}}$ first, we report $\mathrm{M}(g)$, where $g=100\max_k[\tau_k-\hat p_{t,k}]_+$ is the worst remaining gap in percentage points. We compare against \emph{Equal count}, \emph{Equal spend} (for unequal source costs), \emph{Failure-targeted} (proportional to $1-\hat p_{t,k}$), \emph{Target-proportional} (proportional to $\tau_k$), and \emph{Factored Scaling Curves} (FSC)~\cite{zha2025guiding}.

\subsection{Uniform targets: gains grow near the performance ceiling (RQ1)}

\par\smallskip\noindent\textbf{Unit costs.} We first evaluate uniform unit demonstration costs with a shared success target across tasks (Table~\ref{tab:bx-main}). At the 25\% target, Equal count and Target-proportional tie on Peg-Regions at a mean of 327 demonstrations, compared with 399 for BudgetMix. On Cube-3Task, BudgetMix and Failure-targeted are nearly tied (130 and 131 demonstrations). At 50\%, BudgetMix reduces mean collection cost relative to Equal count by 27.0\% on Peg-Regions (699 versus 957) and 12.7\% on Cube-3Task (279 versus 320). Failure-targeted averages 766 and 281 demonstrations, respectively. At 75\%, no method reaches all targets in any seed. BudgetMix has the smallest mean worst-task gap in both domains (9.7 and 8.4~pp), compared with 18.3 and 13.3~pp for Equal count and 11.0 and 11.3~pp for Failure-targeted. These gaps measure performance at the budget cap.

\begin{table}[t]
\centering
\renewcommand{\arraystretch}{1.15}
\caption{Cost (mean $\pm$ sample SD across seeds 31--33), including initial demonstrations, to reach 50\% success on all three tasks simultaneously. All methods achieved 3/3 hits. \textbf{Bold} indicates the lowest mean cost per domain.}
\label{tab:gp_baselines}
\begin{tabular}{@{}l r@{\,$\pm$\,}l r@{\,$\pm$\,}l@{}}
\toprule
& \multicolumn{4}{c}{Cost (demos) $\downarrow$} \\
\cmidrule(l){2-5}
Method & \multicolumn{2}{c}{Peg-Regions} & \multicolumn{2}{c}{Cube-3Task} \\
\midrule
Equal count              & 957            & 151          & 320            & 55          \\
GP-UCB (MAB)             & 899            & 265          & 398            & 173         \\
GP-UCB (BO)              & 899            & 100          & 280            & 28          \\
Contextual GP-UCB        & 1{,}066        & 153          & 346            & 49          \\
\midrule
GP + BudgetMix Stage II  & 799            & 173          & \textbf{260}   & \textbf{28} \\
BudgetMix                & \textbf{699}   & \textbf{100} & 279            & 29          \\
\bottomrule
\end{tabular}
\vspace{-1em}
\end{table}

\par\smallskip\noindent\textbf{GP baselines.} Table~\ref{tab:gp_baselines} compares BudgetMix against three Gaussian process upper confidence bound (GP-UCB) variants and a hybrid that replaces the Stage~I response model with a GP while keeping the Stage~II allocation rule. Because all methods reach the 50\% joint target across all three seeds, their collection costs are directly comparable. On Peg-Regions, BudgetMix achieves the lowest mean cost at 699 demonstrations, a 27.0\% reduction over Equal count and 22.2\% over the best GP-UCB baseline, whereas replacing Stage~I with a GP raises the mean cost to 799. On Cube-3Task, BudgetMix performs comparably to GP-UCB (BO), while GP + BudgetMix Stage~II attains the lowest mean cost at 260 demonstrations. With a GP predictor, the Stage~II allocation rule yields lower mean costs than all three GP-UCB variants in both domains. This comparison evaluates Stage~II as a whole and leaves the contributions of its individual terms unresolved.

\par\smallskip\noindent\textbf{Physical evaluation.} On the Unitree G1, each demonstration costs one unit with a 90\% target per task, evaluated over six banana pick and place trials and nine tube lift trials per checkpoint. Both schedules in Fig.~\ref{fig:g1} begin with five demonstrations per task and finish at 25 each: BudgetMix collects two batches of nine banana and one tube demonstration, followed by two with the reverse split. After 50 demonstrations, neither policy meets both targets, yet BudgetMix succeeds on 5/6 banana trials (83.3\%) versus 2/6 (33.3\%) for Equal count, while both succeed on 6/9 tube trials (66.7\%). This cuts the worst task gap from 56.7~pp to 23.3~pp, a relative reduction of approximately 59\%. With six banana trials, a single outcome shifts success by 16.7~pp, and this comparison cannot isolate collection order from demonstration or training variation.

\subsection{Asymmetric targets: budget shifts to bottleneck tasks (RQ2)}
We next permute targets of 60\%, 50\%, and 40\% across tasks at unit cost (Table~\ref{tab:bx-main}). BudgetMix achieves the lowest mean capped cost in five of the six target permutations. On Peg-Regions, Failure-targeted achieves the lowest mean cost when the left target is 60\% (666 demonstrations versus 699 for BudgetMix and 768 for Equal count). When the middle or right target is 60\%, BudgetMix reduces mean capped cost relative to Equal count by 36.5\% (632 versus 996) and 33.2\% (899 versus 1{,}345), respectively. Equal count misses the right-heavy target in one of three seeds. On Cube-3Task, BudgetMix averages 442, 279, and 263 demonstrations when the highest target is assigned to pushing, picking, and stacking, respectively. The largest advantage occurs for pushing, where both Failure-targeted and Target-proportional average 781 demonstrations. For picking, the difference from Target-proportional is only two demonstrations after rounding.

\subsection{Unequal source costs: cost-aware adaptation across modalities (RQ3)}
\begin{figure}[t]
    \centering
    \includegraphics[width=\columnwidth]{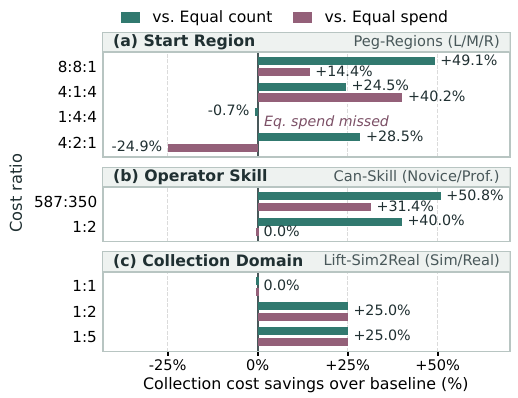}
    \vspace{-1em}
    \caption{BudgetMix collection cost savings across source-price ratios. Bars show percentage savings relative to equal count or equal spend at each method's first checkpoint meeting all targets on evaluation rollouts.}
    \label{fig:rq3-price-ratios}
    \vspace{-1.2em}
\end{figure}

Figure~\ref{fig:rq3-price-ratios} varies relative source prices across three settings, with targets of 50\% on Peg-Regions and Can-Skill, and 90\% on Lift-Sim2Real.  We additionally evaluate LIBERO-3Task with a 75\% target.

\begin{table*}[t]
\centering
\caption{Mean capped cost (RQ4), averaged over 12 seeds per configuration and then across configurations. Misses cost 240. Oracle and LOSO select fixed ratios using all 12 seeds and the other 11, respectively. Frozen-$k$ freezes source proportions after $k$ rounds. Bold marks the lowest cost without offline allocation.}
\label{tab:rq4-fixed-mixture}
\scriptsize
\setlength{\tabcolsep}{3.5pt}
\renewcommand{\arraystretch}{1.0}
\setlength{\aboverulesep}{0.25ex}
\setlength{\belowrulesep}{0.35ex}
\resizebox{\textwidth}{!}{%
\begin{tabular}{@{}lllrrrrrrrrr@{}}
\toprule
& \multicolumn{2}{c}{Heterogeneity} & \multicolumn{2}{c}{Offline allocation} & \multicolumn{5}{c}{Online allocation} & \multicolumn{2}{c}{BudgetMix comparison} \\
\cmidrule(lr){2-3}\cmidrule(lr){4-5}\cmidrule(lr){6-10}\cmidrule(lr){11-12}
Source costs & Response & Target & Oracle & LOSO & Equal count & Frozen-1 & Frozen-2 & Frozen-3 & BudgetMix & Overhead $\downarrow$ & Savings $\uparrow$ \\
\midrule
Equal & Low & Low & 204.7 & 204.7 & \textbf{204.7} & 240.0 & 233.0 & 228.4 & 211.3 & 3.2\% & 7.5\% \\
 & Low & High & 213.8 & 213.8 & 238.7 & 240.0 & 230.7 & 239.6 & \textbf{219.6} & 2.7\% & 4.8\% \\
 & High & Low & 193.6 & 194.2 & 224.0 & 237.3 & 228.8 & 222.3 & \textbf{194.8} & 0.6\% & 12.4\% \\
 & High & High & 199.3 & 200.2 & 230.8 & 237.2 & 224.5 & 227.9 & \textbf{202.5} & 1.6\% & 9.8\% \\
\midrule
Unequal & Low & Low & 204.7 & 204.7 & \textbf{204.7} & 235.7 & 230.8 & 230.3 & 212.2 & 3.7\% & 7.9\% \\
 & Low & High & 213.6 & 213.6 & 238.7 & 240.0 & 233.4 & 234.8 & \textbf{220.0} & 3.0\% & 5.7\% \\
 & High & Low & 193.1 & 194.0 & 224.0 & 233.6 & 225.0 & 223.3 & \textbf{197.5} & 2.3\% & 11.6\% \\
 & High & High & 197.1 & 197.3 & 230.8 & 239.8 & 221.1 & 227.8 & \textbf{200.7} & 1.8\% & 9.2\% \\
\bottomrule
\end{tabular}%
}
\end{table*}

\par\smallskip\noindent\textbf{Start region.} On Peg-Regions, which baseline is cheaper depends on the left, middle, and right price ratio. BudgetMix outperforms both baselines at $8{:}8{:}1$, saving 49.1\% relative to Equal count and 14.4\% relative to Equal spend, and again at $4{:}1{:}4$ with savings of 24.5\% and 40.2\%, respectively. In contrast, outcomes are mixed under the remaining ratios: at $1{:}4{:}4$, BudgetMix costs 0.7\% more than Equal count while Equal spend misses, whereas at $4{:}2{:}1$ it saves 28.5\% over Equal count but costs 24.9\% more than Equal spend.

\par\smallskip\noindent\textbf{Operator skill.} On Can-Skill, the $587{:}350$ novice to proficient ratio reflects mean demonstration lengths in frames, where BudgetMix saves 50.8\% over Equal count and 31.4\% over Equal spend. When proficient demonstrations instead cost twice as much as novice ones, BudgetMix saves 40.0\% over Equal count and ties Equal spend. Unlike the regional setting, Can-Skill evaluates a single task while retaining a meaningful choice between sources; as shown in ~\ref{sec:badmix-outer}, the two task priorities alone cannot distinguish batches of equal cost.

\par\smallskip\noindent\textbf{Domain and task.} On Lift-Sim2Real, BudgetMix matches Equal count at equal prices and saves 25\% when real demonstrations cost two or five times as much as simulated ones. On LIBERO-3Task, BudgetMix reaches all targets at 30 cost units under both $1{:}1{:}1$ and $1{:}1{:}2$, whereas Equal count misses at the cap of 75 units in both cases. Taken together, these results show that BudgetMix adapts effectively across diverse modalities and cost structures.

\subsection{When does continued adaptation reduce cost? (RQ4)}

\par\smallskip\noindent\textbf{Setup.} We run a synthetic sweep over 81 configurations of two tasks drawn from three spline learning curve families, varying learning responses, target gaps, and source costs. Each configuration uses 12 paired seeds, a budget of 24 per step, and a total budget of 240.

\par\smallskip\noindent\textbf{Results.} When both response and target heterogeneity are low, Equal count has a lower mean capped cost than BudgetMix under both equal prices (204.7 versus 211.3) and unequal prices (204.7 versus 212.2). When either form of heterogeneity is high, BudgetMix reduces mean capped cost by 7.8--13.0\% relative to Equal count across the six remaining conditions (Table~\ref{tab:rq4-fixed-mixture}).

To test whether continued updates help, we freeze cumulative source proportions after one, two, or three rounds and evaluate mean capped costs, counting unsuccessful runs at the budget cap (Table~\ref{tab:rq4-fixed-mixture}). Across all eight conditions, BudgetMix lowers mean capped cost by 4.8\% to 12.4\% relative to the best frozen variant. Gains peak when learning responses diverge while target gaps remain similar (12.4\% under equal costs and 11.6\% under unequal costs), whereas Equal count retains a lower mean capped cost under both price settings when both forms of heterogeneity are low.

We also compare against fixed ratios selected offline for each configuration. BudgetMix incurs 0.6--3.7\% overhead relative to the hindsight oracle. Leave-one-seed-out selection also yields lower mean capped costs than BudgetMix in all eight conditions. Thus, continued updates improve on committing to an early mixture, while a fixed ratio chosen from prior runs remains competitive. BudgetMix approaches these costs using only feedback from the current run.

\section{Conclusion}
\label{sec:conclusion}
We established the importance of adaptive demonstration allocation under heterogeneous learning responses, task-specific targets, and collection costs, and proposed BudgetMix, reducing cumulative collection costs by up to half. As a limitation, while uniform allocation remains competitive in simpler settings, BudgetMix incurs no additional data collection or model training costs for mixture allocation. We believe more sophisticated learning response modeling in Stage I could further improve allocation efficiency. An exciting direction for future work is adaptive demonstration allocation across embodiments when training a single shared robot policy.

\newpage
\bibliographystyle{plainnat}
\bibliography{references}

\newpage
\appendices

\section{Response model and decision rule}\label{app:bm-decision}

\colorbox{gray!15}{
    \parbox{0.9\linewidth}{
        \textbf{Hill-climbing tip.} At each hill-climbing step, monitor the training curves to ensure sufficient convergence without overfitting.
    }
}

\subsection{Extra-binomial variation}\label{app:bm-dispersion}
For $M$ independent rollouts with success probability $q_{t,k}$,
the binomial variance of the success count is $M q_{t,k}(1-q_{t,k})$.
When counts vary more than this, the binomial model can overstate
the precision of each evaluation. In~\eqref{eq:inner-bayes},
setting $\phi_k=1$ recovers the binomial likelihood up to a constant.
For $\phi_k>1$, dividing the log-likelihood by $\phi_k$ reduces
the weight of each evaluation relative to the prior. For example,
$\phi_k=2$ halves the contribution of each evaluation to the
log posterior without changing the observed success rate.

\subsection{Laplace approximation}
\label{app:bm-laplace}

Taking the logarithm of the posterior in~\eqref{eq:inner-bayes} gives
\[
\log p(\boldsymbol{\theta}_k\mid\mathcal H_t)
=
\log p(\boldsymbol{\theta}_k)
+\sum_{t'=0}^{t}\ell_{t',k}(\boldsymbol{\theta}_k)
+\mathrm{const.},
\]
where $p(\boldsymbol{\theta}_k)$ is the joint Gaussian
prior defined in Stage I. Differentiating the scaled binomial log-likelihood with
respect to $\boldsymbol{\theta}_k$ yields
\begin{equation}
\nabla_{\boldsymbol{\theta}_k}\ell_{t',k}
=
\frac{y_{t',k}-Mq_{t',k}}{\phi_k}
\nabla_{\boldsymbol{\theta}_k}
\operatorname{logit}q_{t',k}.
\end{equation}

Since $\operatorname{logit}q_{t',k}$ is affine in
$\boldsymbol{\theta}_k$ according to~\eqref{eq:response-model}, its
second derivative vanishes. Furthermore,
\[
\nabla_{\boldsymbol{\theta}_k}q_{t',k}
=
q_{t',k}(1-q_{t',k})
\nabla_{\boldsymbol{\theta}_k}
\operatorname{logit}q_{t',k}.
\]
The negative Hessian of the log-likelihood is therefore
\begin{align}
-\nabla_{\boldsymbol{\theta}_k}^{2}\ell_{t',k}
={}&
\frac{M}{\phi_k}q_{t',k}(1-q_{t',k})
\nonumber\\
&\times
\left(\nabla_{\boldsymbol{\theta}_k}
\operatorname{logit}q_{t',k}\right)
\left(\nabla_{\boldsymbol{\theta}_k}
\operatorname{logit}q_{t',k}\right)^\top.
\end{align}

Let $\boldsymbol{\Lambda}_k$ denote the precision
matrix of the Gaussian prior. Evaluating the negative
Hessian of the log posterior at the MAP estimate
$\widehat{\boldsymbol{\theta}}_{t,k}$ gives
\begin{align}
\boldsymbol{\Sigma}_{t,k}^{-1}
={}&
\boldsymbol{\Lambda}_k+
\frac{M}{\phi_k}
\sum_{t'=0}^{t}
\widehat q_{t',k}(1-\widehat q_{t',k})
\nonumber\\
&\times
\left(\nabla_{\boldsymbol{\theta}_k}
\operatorname{logit}q_{t',k}\right)
\left(\nabla_{\boldsymbol{\theta}_k}
\operatorname{logit}q_{t',k}\right)^\top,
\end{align}
where
$\widehat q_{t',k}
=q_k(\mathbf n_{t'};\widehat{\boldsymbol{\theta}}_{t,k})$.

At an interior MAP estimate, the first-order term
vanishes. A second-order Taylor expansion of the
log posterior gives
\begin{align}
&\log p(\boldsymbol{\theta}_k\mid\mathcal H_t)
\approx
\log p(\widehat{\boldsymbol{\theta}}_{t,k}\mid\mathcal H_t)
\nonumber\\
&\quad-
\frac{1}{2}
(\boldsymbol{\theta}_k-\widehat{\boldsymbol{\theta}}_{t,k})^\top
\boldsymbol{\Sigma}_{t,k}^{-1}
(\boldsymbol{\theta}_k-\widehat{\boldsymbol{\theta}}_{t,k}).
\end{align}

Exponentiating and normalizing this quadratic
approximation yields
\[
p(\boldsymbol{\theta}_k\mid\mathcal H_t)
\approx
\mathcal N(\widehat{\boldsymbol{\theta}}_{t,k},
\boldsymbol{\Sigma}_{t,k}).
\]

\subsection{Prediction anchoring}\label{app:bm-anchoring}
The fitted response curve can differ from the latest observed
success rate $\hat p_{t,k}$ on task $k$. At the current counts
$\mathbf n_t$, we compute the mean predicted success and its
discrepancy from the observation in logit space,
\[
 \begin{aligned}
 \bar q_{t,k}
 &= \frac{1}{R}\sum_{r=1}^{R}
    q_k(\mathbf n_t;\boldsymbol\theta_k^{(r)}),\\
 \delta_{t,k}
 &= \operatorname{logit}\hat p_{t,k}
    -\operatorname{logit}\bar q_{t,k}.
 \end{aligned}
\]
As calibration, we apply the same shift $\delta_{t,k}$ to every posterior draw
$r$ and candidate mixture $\mathbf m$ for task $k$,
\[
 \widetilde q_{t,k}^{(r)}(\mathbf m)
 =\sigma\!\left(
   \operatorname{logit} q_{t,k}^{(r)}(\mathbf m)+\delta_{t,k}
 \right),
\]
where $q_{t,k}^{(r)}(\mathbf m)=
q_k(\mathbf n_t+\mathbf m;\boldsymbol\theta_k^{(r)})$
and $\sigma$ is the sigmoid function. We clip probabilities to
$[10^{-4},1-10^{-4}]$ before taking logits.
In~\eqref{eq:predictive-statistics}, we use the adjusted draws
$\widetilde q_{t,k}^{(r)}(\mathbf m)$ in place of
$q_{t,k}^{(r)}(\mathbf m)$ to compute the predictive mean,
the marginal fifth percentile, and the joint probability of
meeting all targets.

\subsection{MAP estimation of the utility function}
\label{app:bm-selection}

Starting from the Bayesian formulation in~\eqref{eq:outer-bayes},
the MAP estimate over the candidate set $\mathcal E_t'$
is given by
\begin{align}
\mathbf m_t^*
&=\arg\max_{\mathbf m\in\mathcal E_t'}
p_t(\mathbf m\mid O_t,\mathcal H_t)\\
&=\arg\max_{\mathbf m\in\mathcal E_t'}
\big[
\log p_t(O_t\mid\mathbf m,\mathcal H_t)
\nonumber\\
&\hspace{35mm}+
\log p_t(\mathbf m\mid\mathcal H_t)
\big].
\end{align}

To ensure that the improvement likelihood in~\eqref{eq:improvement-likelihood}
defines a valid probability, we choose
\[
u_t\geq
\max_{\mathbf m\in\mathcal E_t'}
\frac{G_t(\mathbf m)}{c(\mathbf m)}.
\]
Since $\mathcal E_t'$ is finite and all candidate costs
are positive, such a bound exists. For the auxiliary
binary variable $O_t$, we define
\[
p_t(O_t=1\mid\mathbf m,\mathcal H_t)
=
\exp\left(
\eta\left[
\frac{G_t(\mathbf m)}{c(\mathbf m)}-u_t
\right]
\right).
\]
The exponent is nonpositive, ensuring a valid probability.
The offset $u_t$ is independent of the candidate mixture.

Substituting this likelihood and the adaptive mixture
prior in~\eqref{eq:mixture-prior} into the log posterior gives
\begin{align}
&\log p_t(\mathbf m\mid O_t=1,\mathcal H_t)
\nonumber\\
&\quad=
\frac{\eta}{c(\mathbf m)}
\left[
G_t(\mathbf m)
+\lambda_s
\frac{\sum_s m_s\widetilde s_{t,s}}{\sum_s m_s}
+\lambda_h
\frac{\sum_s m_s\widetilde h_{t,s}}{\sum_s m_s}
\right]
+\mathrm{const.}
\end{align}

Dropping terms independent of $\mathbf m$ and the common
positive scaling factor $\eta$ yields the utility function
in~\eqref{eq:utility}:
\begin{equation}
U_t(\mathbf m)
=
\frac{1}{c(\mathbf m)}
\left[
G_t(\mathbf m)
+\lambda_s
\frac{\sum_s m_s\widetilde s_{t,s}}{\sum_s m_s}
+\lambda_h
\frac{\sum_s m_s\widetilde h_{t,s}}{\sum_s m_s}
\right].
\end{equation}
Consequently, the MAP estimate is
\[
\mathbf m_t^*
=
\arg\max_{\mathbf m\in\mathcal E_t'}U_t(\mathbf m),
\]
recovering the mixture selection rule in~\eqref{eq:batch-selection}. The auxiliary event $O_t=1$ represents a preference
over candidate mixtures and is distinct from the joint
target-attainment probability $\widehat P_t^{\mathrm{joint}}$,
which determines the candidate search set before MAP
estimation.

\providecommand{\BudgetMixAppendixBreak}{}
\BudgetMixAppendixBreak
\section{Progress and candidate search}
\label{app:bm-protocol}
\noindent\textbf{Recent progress.}
Let $\mathcal W_t=\{\max(0,t-3),\ldots,t\}$ denote
the indices of up to four most recent policy evaluations.
Using the task--source association matrix $A$, we define
the effective cumulative demonstration count associated
with task $k$ at checkpoint $t'$ as
\[
z_{t',k}=\sum_{s=1}^{S} A_{k,s}n_{t',s}.
\]

If at least three distinct values of $z_{t',k}$ occur
within $\mathcal W_t$, we estimate the recent learning
gradient of task $k$ by least squares with an intercept:
\begin{equation}
\hat v_{t,k}=
\frac{
\sum_{t'\in\mathcal W_t}
(z_{t',k}-\bar z_{t,k})
(\hat p_{t',k}-\bar p_{t,k})
}{
\sum_{t'\in\mathcal W_t}
(z_{t',k}-\bar z_{t,k})^2
}.
\label{eq:bm-slope}
\end{equation}
Here, $\bar z_{t,k}$ and $\bar p_{t,k}$ denote the
respective means over $\mathcal W_t$.

Let $\mathcal J_t$ denote the set of tasks with
available slope estimates. We define the maximum
nonnegative learning gradient as
\begin{equation}
v_t^+
=
\max\left(
\{0\}\cup
\{\hat v_{t,k'}:k'\in\mathcal J_t\}
\right).
\label{eq:bm-normalizer}
\end{equation}

The slow-progress score used in~\ref{sec:badmix-outer} is
\begin{equation}
s_{t,k}=
\begin{cases}
1-\dfrac{[\hat v_{t,k}]_+}{v_t^+},
& \begin{aligned}
&k\in\mathcal J_t,\quad v_t^+>0,\\
&\hat p_{t,k}<\tau_k,
\end{aligned}\\[4pt]
0, & \text{otherwise}.
\end{cases}
\end{equation}

For example, three below-target tasks with learning
gradients of $0.02$, $0.005$, and $-0.01$ receive
slow-progress scores of $0$, $0.75$, and $1$,
respectively. If no positive learning gradient is
available, all scores are zero. The estimated gradient characterizes recent learning
progress along the observed hill-climbing trajectory,
rather than the isolated causal effect of any
individual demonstration source.

\par\smallskip\noindent\textbf{Batch constraints.}
For a candidate $\mathbf m\in\mathcal M_t$, let $N=\sum_s m_s$, $b_t=\min(B_t,B_{\mathrm{tot}}-C_t)$, and $c_{\min}=\min_s c_s$. Write $I_{t,s}$ for remaining source inventory and $\gamma_{\min}$ for a minimum count share. The reference search considers batches satisfying
\begin{equation}
 \begin{aligned}
 \ell(N)=\max\{1,\lceil\gamma_{\min} N\rceil\}
 &\le m_s\le I_{t,s}\quad(\forall s),\\
 [b_t-c_{\min}]_+&\le c(\mathbf m)\le b_t .
 \end{aligned}
 \label{eq:bm-eligible}
\end{equation}
When a collection protocol fixes the batch size, we also require $N=N_t$. The minimum share applies to counts, independent of source prices.

\par\smallskip\noindent\textbf{Candidate generation.}
Let $r_N=N-S\ell(N)$. Summing $\binom{r_N+S-1}{S-1}$ over affordable sizes with $r_N\geq0$ bounds the number of batches before inventory and cost filtering. For a bound at most $60{,}000$, the reference search enumerates all admissible batches. Otherwise it selects up to 48 evenly spaced affordable sizes, searches a grid of residual count shares with spacing $0.1$, and includes the least costly allocation at each size. Grid allocations are projected and rounded to integer counts subject to inventory. Only batches satisfying~\eqref{eq:bm-eligible} enter $\mathcal E_t$.

\par\smallskip\noindent\textbf{Allocation and stopping.}
An empty $\mathcal E_t$ ends collection. An empty $\mathcal F_t$ instead activates the shortfall branch. For nonempty $\mathcal E'_t$,~\eqref{eq:utility} selects a maximizer even if all utilities are negative. Ties favor higher $\sum_k w_k\mu_{t,k}(\mathbf m)$, then lower cost.

\BudgetMixAppendixBreak
\section{Submodular Analysis of Policy Hill Climbing}
\label{app:submodular}

\subsection{Diminishing Returns in Robot Policy Learning}

Fix the initial policy $\pi_0$ and dataset $\mathcal D_0$.
Following the cumulative count representation in
\S \ref{sec:bm-setup}, let $\mathbf n\in\mathbb Z_{\geq0}^{S}$
denote the demonstration counts collected since
initialization, and let $\mathbf u$ denote the available
source inventories.

We assume that the true task success probability
$p_k(\mathbf n)$ depends on the cumulative demonstration
counts, independently of their collection order.
For source $s$, define the marginal learning benefit
\begin{equation}
\partial_s p_k(\mathbf n)
=
p_k(\mathbf n+\mathbf e_s)-p_k(\mathbf n),
\end{equation}
where $\mathbf e_s$ is the $s$-th standard basis vector.

We consider the following assumption of approximate
diminishing returns: for any
$\mathbf x\leq\mathbf y$ and
$\mathbf y+\mathbf e_s\leq\mathbf u$,
\begin{equation}
\partial_s p_k(\mathbf x)
\geq
\gamma\,\partial_s p_k(\mathbf y)
\geq 0,
\qquad 0<\gamma\leq1.
\label{eq:dr-assumption}
\end{equation}
The case $\gamma=1$ corresponds to monotone
DR-submodularity on the integer lattice. Values
$\gamma<1$ permit bounded violations of diminishing
returns.

In robot learning, this assumption reflects the decreasing
benefit of collecting additional demonstrations as the
policy acquires the corresponding skills. Importantly,
the assumption concerns diminishing returns both within
and across demonstration sources, including sources
associated with different tasks.

\begin{proposition}[Submodularity of
target-aware progress]
Under~\eqref{eq:dr-assumption}, fixed task targets
$\tau_k$, and positive task weights $w_k$, the accumulated
progress function
\begin{equation}
F(\mathbf n)
=
D_0-D(\mathbf p(\mathbf n))
\label{eq:submodular-progress}
\end{equation}
is normalized, monotone, and satisfies the same
diminishing-returns condition with parameter $\gamma$.
In particular, it is DR-submodular when $\gamma=1$.
\end{proposition}

\noindent\textit{Proof.}
Using the weighted target shortfall in~\eqref{eq:shortfall-gain}, define
$f_k(\mathbf n)=\min\{p_k(\mathbf n),\tau_k\}$.
We can express~\eqref{eq:submodular-progress} as
\begin{equation}
F(\mathbf n)
=
\sum_{k=1}^{K}w_k
\left[f_k(\mathbf n)-f_k(\mathbf 0)\right].
\end{equation}
The marginal improvement of a target-truncated task
success function is
\begin{equation}
\partial_s f_k(\mathbf n)
=
\min\left\{
\partial_s p_k(\mathbf n),
[\tau_k-p_k(\mathbf n)]_+
\right\}.
\end{equation}
By~\eqref{eq:dr-assumption}, the first argument
satisfies approximate diminishing returns, while the
second is nonnegative and nonincreasing in $\mathbf n$.
Consequently,
\begin{equation}
\partial_s f_k(\mathbf x)
\geq
\gamma\,\partial_s f_k(\mathbf y)
\geq0.
\end{equation}
Taking a nonnegative weighted sum preserves this
property.
Furthermore, $F(\mathbf 0)=0$, completing the proof.
\hfill$\square$

This result provides a theoretical justification for the
target-aware gain in~\eqref{eq:shortfall-gain}: improvements beyond an
attained task target contribute no additional coverage,
while improvements toward unmet targets retain their
diminishing-returns structure.

\subsection{Per-Step Collection Efficiency}

At hill-climbing step $t$, collecting a demonstration
mixture $\mathbf m$ advances the cumulative counts from
$\mathbf n_t$ to $\mathbf n_t+\mathbf m$, as described in
\S \ref{sec:bm-setup}. Define the true reduction in target
shortfall as
\begin{equation}
\begin{aligned}
g_t(\mathbf m)
&=F(\mathbf n_t+\mathbf m)-F(\mathbf n_t)\\
&=D_t-D(\mathbf p(\mathbf n_t+\mathbf m)).
\end{aligned}
\label{eq:true-marginal-gain}
\end{equation}

Using the collection cost in~(1), the idealized
per-step allocation problem is
\begin{equation}
\begin{aligned}
\max_{\mathbf m\in\mathbb Z_{\geq0}^{S}}
\quad &g_t(\mathbf m)\\
\text{s.t.}\quad
&c(\mathbf m)\leq\min(B_t,B_{\mathrm{tot}}-C_t),\\
&\mathbf n_t+\mathbf m\leq\mathbf u.
\end{aligned}
\label{eq:local-submodular-maximization}
\end{equation}
This is the oracle counterpart of mixture selection in
~(13), using true rather than predicted learning
benefits. Restating Theorem 1,

\setcounter{theorem}{0}
\begin{theorem}[Per-step approximation]
Under Proposition 1 with $\gamma=1$, there exists a
polynomial-time approximation algorithm returning a
budget-feasible mixture $\mathbf m_t$ satisfying
\begin{equation}
g_t(\mathbf m_t)
\geq
(1-1/e-\varepsilon)
g_t(\mathbf m_t^{\mathrm{opt}}),
\label{eq:local-approximation}
\end{equation}
where $\mathbf m_t^{\mathrm{opt}}$ maximizes
~\eqref{eq:local-submodular-maximization} and
$\varepsilon>0$ is an arbitrarily small approximation
parameter.
\end{theorem}

\noindent\textit{Proof.}
Translation of the argument and subtraction of the
constant $F(\mathbf n_t)$ preserve monotonicity and
DR-submodularity. Hence, $g_t$ is a normalized,
monotone DR-submodular function of $\mathbf m$.
The constraint in
~\eqref{eq:local-submodular-maximization}
is a knapsack constraint with heterogeneous
source-specific collection costs and bounded integer
variables. The approximation guarantee follows from
DR-submodular maximization over the integer
lattice~\cite{soma2018maximizing}.
\hfill$\square$\\

\noindent\textbf{Computational implications.}
Consider equal unit collection costs and an integer
per-step budget $B_t$, with sufficient source inventory.
Exhaustive enumeration of all full-budget mixtures
requires evaluating
\begin{equation}
\binom{B_t+S-1}{S-1}
\end{equation}
candidate mixtures. In contrast, incrementally adding
the demonstration with the largest marginal benefit
requires at most $\mathcal O(SB_t)$ marginal-gain
evaluations and achieves a $(1-1/e)$ approximation.

This is particularly relevant to robot learning when
demonstration sources span multiple tasks, operators,
initial conditions, and collection environments, leading
to a combinatorially large mixture space.
BudgetMix's Stage I response model provides computationally
inexpensive predictions of candidate learning benefits,
avoiding physical collection and policy retraining for
every candidate mixture. The approximation guarantee applies to optimization of
the true DR-submodular gain. Additional eligibility
constraints in Appendix~B and BudgetMix's predictive
utility in~\eqref{eq:utility} require separate consideration, as
discussed below.

\subsection{Cumulative Collection Efficiency}

While~\eqref{eq:local-submodular-maximization}
maximizes improvement within one collection budget,
the overall objective in \S \ref{sec:bm-setup} is to minimize
the cumulative cost required to satisfy every task's
success target. Since $w_k>0$ for every task, we have
\begin{equation}
F(\mathbf n)=D_0
\quad\Longleftrightarrow\quad
p_k(\mathbf n)\geq\tau_k,\quad\forall k.
\end{equation}
Therefore, the global oracle problem can be written as
\begin{equation}
\begin{aligned}
C^*=\min_{\mathbf n\in\mathbb Z_{\geq0}^{S}}
\quad &c(\mathbf n)\\
\text{s.t.}\quad
&F(\mathbf n)=D_0,\\
&\mathbf n\leq\mathbf u.
\end{aligned}
\label{eq:global-submodular-cover}
\end{equation}
Under Proposition 1 with $\gamma=1$, this is a
minimum-cost submodular cover problem on the integer
lattice. The total cost including the initial dataset
is $C_0+C^*$.

Unlike conventional submodular cover, robot policy
hill climbing imposes per-step collection budgets and
potential source-specific eligibility constraints.
These restrictions determine how efficiently the
demonstrations in a target-reaching plan can be acquired
over successive collection steps.\\

\noindent\textbf{Residual fractional-cover cost.}
Let $\mathbf n^*$ denote the cumulative counts of
a feasible reference plan satisfying all task targets.
At step $t$, define the residual counts
\begin{equation}
\mathbf r_t=[\mathbf n^*-\mathbf n_t]_+,
\end{equation}
where the positive-part operator is applied elementwise.

Using the eligible mixture space $\mathcal E_t$ from
Appendix~B, define
\begin{equation}
\begin{aligned}
\Phi_t=\min_{\{z_{\mathbf m}\geq0\}}
\quad&
\sum_{\mathbf m\in\mathcal E_t}
z_{\mathbf m}c(\mathbf m)\\
\text{s.t.}\quad&
\sum_{\mathbf m\in\mathcal E_t}
z_{\mathbf m}\min\{m_s,r_{t,s}\}
\geq r_{t,s},
\quad\forall s:r_{t,s}>0.
\end{aligned}
\label{eq:fractional-cover-cost}
\end{equation}
The coefficients $z_{\mathbf m}$ are auxiliary proof
variables and do not correspond to fractional
demonstrations being collected.
If the residual counts cannot be covered by the eligible
mixtures, $\Phi_t=\infty$.

The quantity $\Phi_t$ characterizes the collection
restrictions imposed by per-step budgets, source minima,
inventory, and candidate-mixture selection relative to
the reference plan.\\

\begin{lemma}[Available improvement per
unit collection cost]
Under Proposition 1, whenever $D_t>0$ and
$\Phi_t<\infty$,
\begin{equation}
\max_{\mathbf m\in\mathcal E_t}
\frac{g_t(\mathbf m)}{c(\mathbf m)}
\geq
\frac{\gamma D_t}{\Phi_t}.
\label{eq:available-density}
\end{equation}
\end{lemma}

\noindent\textit{Proof.}
Starting from $\mathbf n_t$, order the residual
demonstrations in $\mathbf r_t$ arbitrarily.
Let $W_s$ denote the sum of marginal improvements
associated with source $s$ along this sequence.
By monotonicity and the feasibility of the reference plan,
\begin{equation}
\sum_{s=1}^{S}W_s
=
F(\mathbf n_t+\mathbf r_t)-F(\mathbf n_t)
=
D_t.
\end{equation}

For a candidate mixture $\mathbf m$, retain a uniformly
selected subset of $\min\{m_s,r_{t,s}\}$ residual
demonstrations from each source $s$ for which
$r_{t,s}>0$, preserving their original ordering.
Every retained demonstration has a weakly smaller
preceding count vector than in the full reference
sequence. By~\eqref{eq:dr-assumption}, its marginal
improvement is at least $\gamma$ times its marginal
improvement in the reference sequence.

Taking expectations over the retained demonstrations
and using monotonicity yields
\begin{equation}
g_t(\mathbf m)
\geq
\gamma\sum_{s:r_{t,s}>0}
\frac{\min\{m_s,r_{t,s}\}}{r_{t,s}}W_s.
\end{equation}

For any feasible fractional cover in
~\eqref{eq:fractional-cover-cost}, multiply by
$z_{\mathbf m}$ and sum over eligible mixtures to obtain
\begin{equation}
\sum_{\mathbf m\in\mathcal E_t}
z_{\mathbf m}g_t(\mathbf m)
\geq
\gamma D_t.
\end{equation}
On the other hand,
\begin{equation}
\begin{aligned}
&\sum_{\mathbf m\in\mathcal E_t}
z_{\mathbf m}g_t(\mathbf m)
\leq
\left(
\max_{\mathbf m\in\mathcal E_t}
\frac{g_t(\mathbf m)}{c(\mathbf m)}
\right)
\sum_{\mathbf m\in\mathcal E_t}
z_{\mathbf m}c(\mathbf m).
\end{aligned}
\end{equation}
Choosing the minimum-cost fractional cover proves
~\eqref{eq:available-density}.
\hfill$\square$

\section{Experimental protocols and additional results}
\label{app:comparisons}

\subsection{Cost and target attainment}
At unit prices, collection cost counts all demonstrations,
including the initial dataset. A joint hit requires all task
targets to be met at the same development evaluation
checkpoint. For Peg-Regions and Cube-3Task, we report the
mean and sample standard deviation of collection costs
across seeds 31--33, assigning the total budget of 1,500
demonstrations to each unsuccessful run. When all three
seeds miss their targets, we instead report the mean and
sample standard deviation of the final worst-task gap in
percentage points.

We compute percentage savings relative to a baseline as
\[
100\left(1-\frac{\bar C_{\mathrm{BM}}}
{\bar C_{\mathrm{baseline}}}\right),
\]
where $\bar C_{\mathrm{BM}}$ and $\bar C_{\mathrm{baseline}}$
denote the respective unrounded mean capped costs.
Negative savings indicate higher collection costs.
For unsuccessful runs, the capped cost represents the
available budget and does not estimate the additional
cost required to reach the targets.

\par\smallskip\noindent\textbf{Policy training.}
On Peg-Regions and Cube-3Task, we train the Diffusion Policy using AdamW (learning rate $10^{-3}$, weight decay $10^{-6}$, batch size 256) with a 200-update warmup and cosine decay to zero over 6,400 updates. We train the initial policy from random initialization and, at each subsequent hill-climbing step, fine-tune the previous checkpoint for another 6,400 updates on all accumulated demonstrations. Each fine-tuning step resets the AdamW state (with no carried-over moments) and restarts the warmup and cosine schedule, while EMA weights are reinitialized from the step's checkpoint.

\subsection{GP baseline implementations}
\label{app:gpucb-stage1}

Conventional Bayesian optimization (BO)~\cite{frazier2018tutorial} and multi-armed bandits (MAB) sequentially evaluate candidate configurations or arms to identify or exploit high-performing alternatives, even under budget constraints~\cite{nguyen_cupid_2026}. Such exploratory evaluations can be prohibitively expensive in robot learning when they require physical data collection and policy retraining. In contrast, BudgetMix explicitly models how cumulative demonstration counts influence task-specific success rates, \emph{enabling Stage I to predict the learning benefits of arbitrary candidate mixtures without physically collecting them or retraining the policy for each candidate}. Furthermore, each selected mixture modifies the shared policy and alters subsequent learning returns. The objective is not to identify a fixed optimal mixture but to adaptively allocate demonstrations to minimize cumulative collection costs until all task-specific performance targets are simultaneously satisfied. At each hill-climbing step, GP-UCB~\cite{srinivas2009gaussian}
selects either a source to receive 80\% of the batch (MAB)
or a complete allocation from the eligible mixtures (BO).
Both baselines collect only the selected batch and fine-tune
the current policy once, using the resulting cost-normalized
reduction in mean target shortfall as the reward.

\par\smallskip\noindent\textbf{GP-UCB reward and acquisition.}
The three GP-UCB variants model the reduction in target
shortfall $D(\mathbf p)=\tfrac13\sum_{k=1}^3[0.5-p_k]_+$.
After collecting batch $\mathbf m_t$ and updating the policy,
they observe the reward
\[
 r_t=\frac{B_t}{c(\mathbf m_t)}
 \bigl[D(\hat{\mathbf p}_t)-D(\hat{\mathbf p}_{t+1})\bigr],
\]
where $B_t$ is the round budget. Each variant uses a
zero-mean Gaussian process (GP) with prior standard deviation
$0.10$ and maximizes the posterior mean reward plus twice
the latent posterior standard deviation. Initial ties favor
batches whose count shares are closest to the normalized
task shortfalls.

\par\smallskip\noindent\textbf{GP-UCB (MAB).}
Each source is an independent arm. Pulling an arm maximizes
its share of the batch subject to a 10\% minimum count
share per source. The selected source receives 80\% of the
batch and the other two receive 10\% each.

\par\smallskip\noindent\textbf{GP-UCB (BO).}
We search the eligible mixtures $\mathcal E_t$ using a
Mat\'ern-$5/2$ kernel with length scale $0.35$ on the
normalized batch counts $\mathbf m/B_t$.

\par\smallskip\noindent\textbf{Contextual GP-UCB.}
We multiply the batch kernel from GP-UCB (BO) by a
Mat\'ern-$5/2$ kernel with unit length scale on the context
$(\mathbf n_t/(3B_t),\hat{\mathbf p}_t/0.30)$.
This allows the predicted reward of a mixture to vary with
cumulative source counts and current task performance.

\par\smallskip\noindent\textbf{GP + BudgetMix Stage~II.}
We fit an independent GP to each task's success logit
using the full count vector $\mathbf n$. Each GP uses a
Mat\'ern-$5/2$ kernel with length scale $2B_t$ and prior
standard deviation $1.5$. For $y$ successes in $M$ rollouts,
we model $\operatorname{logit}((y+0.5)/(M+1))$ and use the
latest smoothed logit for that task as the constant mean.
Both this variant and BudgetMix anchor 400 posterior draws
to the latest evaluation in logit space
(Appendix~\ref{app:bm-anchoring}). Both use the same 95\%
joint target-attainment threshold, target-aware gain $G_t$,
bonus weights $\lambda_s=\lambda_h=0.05$, and cost
normalization. Only the Stage~I predictor changes.

\par\smallskip\noindent\textbf{Evaluation protocol.}
For each domain and seed (31--33), all six methods share
the same initial checkpoint, initial data, and evaluation
splits. Peg-Regions starts with 33 demonstrations per region
and allows 100 per round. Cube-3Task starts with 16 per task
and allows 50 per round. Each demonstration costs one unit,
and the initial data count toward the 1,500-unit budget.
Equal count collects complete triples, one demonstration per
source. After each collection round, we fine-tune the shared
Diffusion Policy for 6,400 updates on all accumulated data.
We evaluate the holdout set once, at the first checkpoint
where all three development success rates reach 50\% or,
if none does, at the final checkpoint.

\subsection{Synthetic heterogeneity and joint attainment}
We use 81 two-task configurations from three spline learning-curve
families, with 12 paired seeds per configuration, a step budget
of 24, and a total budget of 240.

\begin{table}[t]
\centering
\scriptsize
\setlength{\tabcolsep}{2.4pt}
\renewcommand{\arraystretch}{1.12}
\caption{Synthetic heterogeneity sweep (RQ4, all values in \%). Imb. and Shift measure mixture asymmetry and step-to-step change. Attain. compares BudgetMix vs. Equal count. Saved is median cost savings on paired joint hits.}
\label{tab:rq4_v12}
\resizebox{\columnwidth}{!}{%
\begin{tabular}{@{}llrrr@{\hspace{7pt}}rrr@{}}
\toprule
\multicolumn{2}{c}{Heterogeneity} & \multicolumn{3}{c}{Equal costs} & \multicolumn{3}{c}{Unequal costs} \\
\cmidrule(lr){1-2}\cmidrule(lr){3-5}\cmidrule(lr){6-8}
Resp. & Tgt. & Imb./Shift & Attain. & Saved & Imb./Shift & Attain. & Saved \\
\midrule
Low  & Low  & 27.8/27.6 & 100/100   & 0.7  & 30.6/25.1 & 100/100   & 0.3  \\
Low  & High & 29.9/23.8 & 100/98.2  & 11.0 & 32.2/24.5 & 100/98.2  & 10.6 \\
High & Low  & 29.4/25.3 & 100/99.9  & 13.4 & 32.2/23.3 & 100/99.9  & 11.5 \\
High & High & 31.5/21.3 & 99.1/96.6 & 13.4 & 34.0/22.9 & 99.3/96.6 & 12.1 \\
\bottomrule
\end{tabular}%
}
\end{table}

Table~\ref{tab:rq4_v12} reports the fraction of runs in which each
method meets both targets at a single checkpoint. For a matched
pair in which both methods succeed, let $C_{\rm BM}$ and
$C_{\rm equal}$ denote their respective first-hit costs.
The Saved column reports the median of
$100(1-C_{\rm BM}/C_{\rm equal})$ over these pairs.
A miss contributes to the attainment rate but has no observed
first-hit cost.

When both forms of heterogeneity are low, both methods reach
the targets in every run and median savings are below 1\%.
When both are high, BudgetMix reaches the targets in 99.1\%
of runs under equal costs and 99.3\% under unequal costs,
compared with 96.6\% for Equal count in both cases.
Under equal costs, the low--low and high--high groups differ
in both mixture imbalance (27.8\% versus 31.5\%) and shift
(27.6\% versus 21.3\%). A more uneven mixture can therefore
coincide with smaller changes between rounds.

\subsection{Fixed mixtures and continued adaptation}
Even with perfect attainment, the median of paired savings can
differ in sign from the saving computed from group means.
For the fixed-mixture comparison, we include every run.
We assign a cost of 240 to every unsuccessful run. For each
method we first average capped costs over seeds within each
configuration, then average the configuration means within
each heterogeneity group and price condition.

For each configuration, the hindsight oracle selects a fixed
source ratio using all 12 seeds. Leave-one-seed-out allocation
chooses a ratio using the other 11 seeds for each held-out run.
Frozen-$k$ follows BudgetMix for $k\in\{1,2,3\}$ rounds and
then fixes the cumulative source proportions observed through
round $k$. These comparisons distinguish the value of continued
updates from that of access to prior runs.

Let $B$, $O$, and $F_k$ denote the displayed group mean
costs for BudgetMix, the fixed oracle, and Frozen-$k$.
The overhead and savings columns in
Table~\ref{tab:rq4-fixed-mixture} report
\[
  100(B/O-1)
  \quad\mathrm{and}\quad
  100\left(1-B/\min_{k\in\{1,2,3\}}F_k\right),
\]
respectively. The best freeze point is selected for each
group, so this comparison does not assume a single freeze
point is optimal across all conditions.

\subsection{Physical evaluation}
At the final checkpoint, the average of the two observed success rates for BudgetMix is
\[
 \tfrac12(5/6+6/9)=0.75.
\]
For Equal count it is $\tfrac12(2/6+6/9)=0.50$. Taking an unweighted average gives equal importance to the two tasks despite their different trial counts.

At the 90\% target the limiting task is tube lift for BudgetMix and banana pick-and-place for Equal count. Their worst-task shortfalls are $0.9-6/9$ and $0.9-2/6$, respectively. The relative reduction in the worst gap is
\[
 1-\frac{0.9-6/9}{0.9-2/6}=\frac{10}{17}\approx 58.8\%.
\]
Neither schedule meets both targets. These estimates describe
the observed trials at the same budget of 50 demonstrations.

\end{document}